\documentclass[11pt]{article}
\usepackage[margin=1in]{geometry}
\usepackage{booktabs}
\usepackage{amsmath}
\usepackage{hyperref}
\usepackage{microtype}

\title{Where Greedy Evaluation Noise Comes From:\\
Request Order, Compile Cache, Device, and Server State\\
in vLLM on Blackwell GPUs}
\author{Stephen J. Ronan, MD\\RonanLabs\\Blackhawk, CA, USA}
\date{November 2026}

\begin{document}
\maketitle

\begin{abstract}
Temperature-zero (``greedy'') evaluation is widely treated as repeatable.
We report two studies of Qwen3 models served by vLLM on NVIDIA Blackwell
GPUs. In an exploratory protocol validation (Qwen3-1.7B, HTTP server,
GB300), an identical greedy rerun in the same server process reproduced
$32.0\%$ of MMLU-Pro outputs byte for byte; verdicts agreed on $91.7\%$,
a rerun standard error of about $0.4$ points at $n=6{,}016$ but $1.9$ at
$n=250$. Output budgets truncated a fifth to a quarter of answers, and an
IFEval checker in lm-evaluation-harness re-draws missing arguments from
Python's global random generator. In a preregistered decomposition
(Qwen3-4B-Instruct-2507, $2{,}244$ items, vLLM's offline engine with
fixed scheduler caps, four Blackwell GPUs), warm restarts in the same
request order flipped $0$--$0.013\%$ of graded answers on a GB300, an RTX
PRO 6000 and a GB10, but $2.7\%$ on a consumer RTX 5080. Moving between
GPUs flipped $3.8$--$5.0\%$ (confirmatory pair: excess $3.9$ points, 95\%
CI $2.9$--$5.0$), and, descriptively, shuffling the request order
($3.7$--$4.6\%$) or compiling from an empty cache (up to $4.7\%$) flipped
comparable amounts. Batch-invariant mode made the RTX PRO 6000, GB10 and
RTX 5080, which share one tuned-kernel table, byte-identical within and
across devices, but GB300 outputs still depended on compile-cache state
and matched no other GPU. A
serving-path screen located most of the first study's noise in dynamic
batching: fresh HTTP servers at concurrency $96$ disagreed on
$4.7$--$6.1\%$ of graded answers, while the offline engine, and the same
server at concurrency one, reproduced every text. A floor measured on one
device, in one order, from one cache state understates the noise a reader
will meet; we give the checks that catch each source.
\end{abstract}

\section{Introduction}

Benchmark comparisons of small language models routinely turn on gaps of
one to three points. The usual defence against sampling noise is greedy
decoding: at temperature zero the model always picks the argmax token, so
the evaluation is assumed repeatable by construction. Production inference
servers, however, do not compute sequences in isolation. Continuous
batching mixes requests into shared kernels whose floating-point reduction
order can depend on batch composition, kernels are selected or autotuned
at startup, and different GPUs run different kernels. Any of these can
change a low-order bit of a logit, and one flipped token changes the rest
of the answer~\cite{he2025,yuan2025}.

Rane~\cite{rane2026} recently measured this noise on one GPU: with
Qwen3-4B-Instruct-2507 in vLLM's offline engine, fresh-process restarts
flipped $1.38\%$ of graded answers and reordering the same requests
$1.72\%$, and serving changes advertised as exact stayed inside that
floor. Blagojevich and Sunderland~\cite{blagojevich2026} measured restart
floors for decision models on one GB10 and showed that a single restart
pair can understate the floor several-fold. Both name a single device as
a limitation. This paper asks what a floor measured on one device in one
configuration is worth to someone who reruns the evaluation elsewhere.

It does so in two parts. Study~A (Section~\ref{sec:studya}) is what we
observed while validating an evaluation harness for a fine-tuning study,
before any training comparison: low rerun identity through an HTTP server,
budget truncation, a cross-chip comparison, batch-invariant parity on
three benchmarks, and a scorer bug. It was not preregistered and several
of its comparisons are confounded, which we state. Study~B
(Section~\ref{sec:studyb}) is a preregistered experiment designed to take
the Study~A observations apart: per device, cold and warm restarts, a
same-process rerun and shuffled request orders, with and without
batch-invariant kernels, on two Blackwell GPUs (plus a GB10 and a
consumer RTX 5080, reported descriptively), and a serving-path screen on
Study~A's own configuration.

The findings, in order of how much they should change practice:
(1) a warm-restart floor near zero (on three of four GPUs; $2.7\%$ on the
consumer card) does not transfer to another GPU (a
pattern known at the token level~\cite{cooper2026}, here in graded
answers), and does not even survive a change of request order on the
same GPU: device,
order and cold compilation each flip up to about $5\%$ of graded answers,
with overlapping intervals; (2) batch-invariant kernels remove the order
effect everywhere, and make three GPUs that share a kernel table, a
desktop card included, agree byte for byte, but not the GB300; (3) through an HTTP server at production concurrency the floor between
fresh servers is already a few percent, because which requests share a
forward pass depends on arrival timing, which is why our first study's rerun noise was four to six
times Rane's; (4) set size decides
whether a given rerun spread matters; (5) output budgets and scorer state
add their own silent terms. Everything here is one engine on one GPU family; the claim is not
that these rates transfer, but that each source is cheap to measure and
expensive to ignore.

\section{Related Work}
\label{sec:related}

\paragraph{Nondeterminism at temperature zero.} Atil et
al.~\cite{atil2024} reran temperature-zero prompts against commercial
APIs and found that raw outputs rarely matched while parsed answers
mostly did. Song et al.~\cite{song2024} argue that evaluation should
account for nondeterminism but treat greedy decoding as the stable
baseline. Pape et al.~\cite{pape2026} hold weights, decoding and hardware
fixed and find that the inference engine alone moves greedy scores by up
to $16.6$ points, partly through hidden defaults and partly through
prefix caching, CUDA graphs and kernel tie-breaking; their vLLM scores
also vary across repeated greedy runs at batch size one. Yuan et
al.~\cite{yuan2025} show that batch size, GPU count and GPU type move
greedy reasoning accuracy under BF16. He and Thinking Machines
Lab~\cite{he2025} trace serving nondeterminism to kernels that are not
batch-invariant and demonstrate batch-invariant kernels as the remedy,
which vLLM exposes as a serving mode~\cite{vllmbi} and SGLang as a
deterministic mode~\cite{sglang2025}.

\paragraph{Noise floors.} Rane~\cite{rane2026} is the closest work:
preregistered, Qwen3-4B-Instruct-2507, vLLM offline, one RTX 5070 Ti,
$3{,}380$ items, three restarts and two reorderings as floors, nine
one-factor serving changes, and the same under batch-invariant mode,
where restarts and reorderings were identical on all texts. Its
recommendation, to certify under batch invariance or against a floor
from at least three replicas and to report the paired flip rate with a
cluster-bootstrap interval, is the method we adopt in Study~B.
Blagojevich and Sunderland~\cite{blagojevich2026} measure restart,
engine, batch-size and kernel-selection floors for two decision models
on one GB10 and associate a cold compile with a larger restart floor.
Kadadekar~\cite{kadadekar2026} applies vLLM's batch-invariant mode to
safety evaluation and finds that it removes batch-conditioned refusal
flips. Chu et al.~\cite{chu2026} find batch-induced token flips are rare
per decoding step and predicted by small top-two margins, and Rane finds
that margin predicts flips (AUC $0.89$) about as well as output length
alone ($0.88$).

\paragraph{Process state and caches.} Patodiya~\cite{patodiya2026} shows
that in vLLM with prefix caching on (serial requests, batch size one),
two greedy passes served from one process diverged on $9$--$28\%$ of
agentic episodes while passes on fresh servers did not, and in llama.cpp
an intervening pass changed what the second pass inherited. vLLM issue \#58899~\cite{vllm58899} reports greedy
outputs changing between restarts even with
\texttt{VLLM\_BATCH\_INVARIANT=1}, because Inductor picks some reduction
kernel configurations by timing at startup; comments add a cross-process
failure for Qwen3-4B on an RTX 4090 and compile-cache-load-dependent
outputs on an RTX PRO 6000 Blackwell.

\paragraph{Across devices.} Zhang et al.~\cite{zhangspec2025} find that
vLLM's batch-invariant mode reproduced batch-size-one outputs on $80/80$
prompts on an H100 but $62/80$ on an A100. Qin et al.~\cite{qin2026}
report logit-level divergence in the batch-invariant mode under chunked
prefill and prefix reuse. Cooper et al.~\cite{cooper2026} show the
cross-device pattern at the token level: on A100, L40S and H100 under
vLLM, an FP32-compute mitigation had zero same-GPU divergence across
seeds yet still diverged across GPUs on up to $0.51\%$ of problems, and
unmitigated BF16 Qwen3-4B-Instruct-2507 diverged across GPUs on most
problems; they report token streams rather than graded answers, and test
no Blackwell parts and not vLLM's batch-invariant mode.
DriftBench~\cite{vitale2026} measures functional flip rates across GPUs,
engines and precisions against one baseline run and reports small
cross-GPU drift at fixed precision under single-request serving; it does
not measure a same-device floor. That a same-device floor does not bound
cross-device divergence is therefore known at the token level; we measure
it in graded answers, on Blackwell parts, against fresh-restart floors.
Lu and Ni~\cite{luni2026} find that vLLM reruns on a GH200 are bitwise
identical only when they reuse the same autotuned kernel selection, and
Li et al.~\cite{li2026flide} find that moving from one to $64$ clients
alone changed up to $3.2\%$ of single-token decisions in vLLM (a 0.8B
model; $0.5\%$ or less at 4B and above).

\paragraph{Evaluation variance, budgets, harnesses.} Madaan et
al.~\cite{madaan2024} quantify seed and training-run variance;
Miller~\cite{miller2024} sets out standard errors for paired comparisons;
Hochlehnert et al.~\cite{hochlehnert2025} show reasoning scores moving
with decoding, seeds, hardware and software. Budget-dependent scores and
rankings are known~\cite{desouza2026,verma2026}. Biderman et
al.~\cite{biderman2024} describe reproducibility pitfalls and
lm-evaluation-harness~\cite{lmeval}; IFEval~\cite{ifeval} introduced the
checkers whose missing-argument path we describe.

\section{Study A: protocol validation on Qwen3-1.7B}
\label{sec:studya}

\paragraph{Setup.} Qwen3-1.7B (post-trained, non-thinking mode), served
by vLLM~\cite{vllm} through its OpenAI-compatible HTTP server (image
\texttt{vllm/vllm-openai:nightly-af7f9488}; attention backend and server
argv were not logged, so prefix caching was at vLLM's default, which is
on). Protocol runs used one NVIDIA GB300 (DGX Station); cross-chip runs
added an RTX PRO 6000 Blackwell Max-Q and DGX Spark GB10 systems.
Development splits: GSM8K ($n=659$), MATH-500 ($n=250$), MMLU-Pro
($n=6{,}016$), IFEval strict prompt-level ($n=270$), LiveCodeBench
($n=65$). A smoke test under the vendor's non-thinking sampling settings
gave MATH-500 $73.2$ and IFEval $66.3$, near the Qwen3 report's~\cite{qwen3}
$73.0$ and $68.2$. Greedy runs use temperature $0$, request seed $0$,
thinking off, client concurrency $64$ for the tight-budget runs ($32$ on
DGX Spark 2) and $96$ for the 4K and batch-invariant GB300 runs ($128$ on
the Sparks), no speculative decoding. Per-item budgets in the first
greedy protocol came from the eval files ($1{,}024$ tokens; $512$ for
MMLU-Pro); the ``4K'' runs set every item to $4{,}096$. Two generations
are identical if the stored strings are byte-equal, item-aligned by id;
all counts below were recomputed from stored generations.

\subsection{Output budgets truncate first}

Table~\ref{tab:budget} shows truncation (\texttt{finish\_reason=length})
under the first greedy protocol and in the first 4K run. The two runs are
different server processes, so headline deltas mix the budget with rerun
noise; the stratified split is the honest version. On MMLU-Pro the
$1{,}514$ truncated items recovered from $7.5$ to $33.8$ at 4K, while the
$4{,}502$ already-finished items moved from $48.1$ down to $47.2$. On
MATH-500 the $55$ truncated items recovered from $3.6$ to $38.2$, while
the $195$ finished items moved from $85.1$ down to $81.0$, a $-4.1$ move
on the same order as the $+4.4$ headline. The 4K scores remain censored
($153/6{,}016$ and $12/250$ still truncate). The observation that prompted
the test, an 8B MATH-500 gap of $76.4$ greedy-tight vs.\ $84.8$ sampled,
changed budget and sampling together and is a hypothesis, not evidence.

\begin{table}[t]
\centering
\caption{Truncation under per-item budgets vs.\ a uniform $4{,}096$-token
budget (Study~A; greedy, Qwen3-1.7B, GB300; two server processes).}
\label{tab:budget}
\begin{tabular}{lrrrr}
\toprule
Benchmark & $n$ & Item budget & Truncated & At 4K \\
\midrule
MATH-500 & 250 & 1,024 & 55 (22.0\%) & 12 (4.8\%) \\
MMLU-Pro & 6,016 & 512 & 1,514 (25.2\%) & 153 (2.5\%) \\
GSM8K & 659 & 1,024 & 2 (0.3\%) & 1 (0.2\%) \\
IFEval & 270 & 1,024 & 23 (8.5\%) & 15 (5.6\%) \\
LiveCodeBench & 65 & 1,024 & 13 (20.0\%) & 10 (15.4\%) \\
\bottomrule
\end{tabular}
\end{table}

\subsection{A same-process rerun does not reproduce itself}
\label{sec:rerun}

With the budget fixed at $4{,}096$, we reran the identical greedy
evaluation through the same GB300 server process (Table~\ref{tab:rerun}).
Byte identity was $32.0\%$ on MMLU-Pro and $26.8\%$ on MATH-500. Verdict
agreement (the same correct/incorrect outcome) was far higher ($91.7\%$
and $91.2\%$). What matters for a claimed gap is the discordant pairs. A
paired standard error from those counts, $\sqrt{d}/n$ over $d$ discordant
items, is about $0.4$ points on MMLU-Pro ($243$ lost, $254$ gained) and
about $1.9$ on MATH-500 ($9$ lost, $13$ gained). So the observed MATH-500
move ($71.6 \to 73.2$, $n=250$) is unremarkable rerun noise, while a
one-point MMLU-Pro gap at $n=6{,}016$ would be well outside it. Exact
McNemar tests on the discordant counts give $p=0.65$ (MMLU-Pro), $0.52$
(MATH-500), $0.55$ (GSM8K) and $1.00$ (IFEval): no net direction, only
churn. Diverged outputs were longer (median completion tokens for
identical vs.\ differing outputs: $153$ vs.\ $400$ on MMLU-Pro, $312$
vs.\ $629$ on MATH-500, $248$ vs.\ $1{,}154$ on LiveCodeBench).

The graded flip rates here ($8.3\%$ on MMLU-Pro, $8.8\%$ on MATH-500,
$6.8\%$ on GSM8K, $7.0\%$ on IFEval) are four to six times Rane's restart
floor for Qwen3-4B. This rerun was not designed to say why. A full
presence-penalty pass ran on the same server process between the two
greedy runs, prefix caching was on by default, and client concurrency was
$96$. Patodiya~\cite{patodiya2026} shows that the same process with
prefix caching on makes vLLM passes diverge where fresh servers do not
(at batch size one), and that intervening traffic matters (in
llama.cpp). Study~B measures the process,
order and cache terms directly, and its serving-path screen re-runs this
configuration one factor at a time (Section~\ref{sec:screen}).

\begin{table}[t]
\centering
\caption{Study~A: identical greedy evaluation run twice through one
server process (4K budget, GB300; a presence-penalty pass ran in
between). IFEval scores predate the per-item scorer seeding of
Section~\ref{sec:ifeval}.}
\label{tab:rerun}
\begin{tabular}{lrrrrr}
\toprule
Benchmark & $n$ & Identical & Disc. (lost, gained) & Run 1 & Run 2 \\
\midrule
MMLU-Pro & 6,016 & 1,927 (32.0\%) & 243, 254 & 43.8 & 44.0 \\
MATH-500 & 250 & 67 (26.8\%) & 9, 13 & 71.6 & 73.2 \\
GSM8K & 659 & 306 (46.4\%) & 25, 20 & 82.1 & 81.3 \\
IFEval & 270 & 96 (35.6\%) & 10, 9 & 68.9 & 68.5 \\
LiveCodeBench & 65 & 48 (73.8\%) & -- & 12.3 & 12.3 \\
\bottomrule
\end{tabular}
\end{table}

\subsection{Across chips, and batch-invariant parity}
\label{sec:bi}

The tight-budget greedy protocol, one run per machine, gave six-domain
composites of $54.40$ (RTX PRO 6000), $54.31$ (GB300) and $54.75$ (DGX
Spark 2), while single benchmarks differed by up to $3.3$ points (IFEval,
about $9$ items). With one run per machine this cannot separate chip from
rerun noise; Study~B does.

With \texttt{VLLM\_BATCH\_INVARIANT=1}, two greedy passes through one
GB300 server were byte-identical on $1{,}179/1{,}179$ prompts (GSM8K,
MATH-500, IFEval), and identical to separate runs on DGX Spark 1 and DGX
Spark 3 (two GB10 boards; concurrency $96$ vs.\ $128$). MMLU-Pro and the
RTX PRO 6000 were not in this comparison, and compile-cache state was not
logged. Study~B shows that this parity cannot be assumed in general: for
Qwen3-4B, batch-invariant outputs on the GB300 depended on cache state
and differed from the RTX PRO 6000's (Section~\ref{sec:b-bi}). The
invariant runs also did not preserve the default-serving score point
(MATH-500 $74.4$ vs.\ $71.6$ and $73.2$).

\subsection{A scorer that re-draws its own rubric}
\label{sec:ifeval}

The two batch-invariant GB300 runs had identical generations but IFEval
scores of $69.6$ and $69.3$. The IFEval checkers vendored in
lm-evaluation-harness (\texttt{lm\_eval.tasks.ifeval}, $0.4.13$ and
current main at filing) drop falsy instruction kwargs before constructing
each checker, and the checkers fill missing arguments from Python's
global \texttt{random} inside \texttt{build\_description()} (about $25$
call sites, e.g.\ a number-of-sentences threshold and its relation). The
verdict for a fixed response therefore depends on how many random draws
preceded it in the process. A minimal reproduction, one fixed
three-sentence response scored both \texttt{True} and \texttt{False},
was filed as lm-evaluation-harness issue \#4602; our harness seeds per
item. Langdetect seeding is a separate, already-reported source
(\#4213).

\section{Study B: a preregistered decomposition}
\label{sec:studyb}

\paragraph{Design.} Preregistered before execution (public protocol,
RonanLabsAI/preregistrations PR \#9, merge commit \texttt{2692e6c}, with
dated amendments \#10 and \#11 logged before the outputs they
affect)~\cite{r1prereg}. Model Qwen3-4B-Instruct-2507, bf16 weights and
KV cache, greedy, $2{,}244$ items: the Study~A development sets for
GSM8K ($659$), MATH-500 ($250$), IFEval ($270$) and LiveCodeBench ($65$)
plus a stratified $1{,}000$-item MMLU-Pro subsample, budget $4{,}096$.
One pinned vLLM build (nightly \texttt{3f1bcfd8}, one image digest on
every Docker device), vLLM's offline engine with fixed scheduler caps on
every device ($32$ sequences, $8{,}192$ batched tokens, $2{,}048$ KV
blocks, prefix caching off, chunked prefill on, CUDA graphs on,
FlashAttention forced), TF32 off. The preregistered scheduler-match check
passed: every run of the confirmatory pair processed the same
$374{,}226$ prompt tokens. Preemption counts are equal within a device
and cache state but differ between devices ($1{,}524$ vs.\ $1{,}786$ in
warm default runs), so under default kernels the device contrast
includes scheduling differences that follow from different outputs;
batch-invariant mode isolates the kernel part. Per device and mode (default, batch-invariant): five fresh
container restarts, two from an empty compile/autotune cache (cold) and
three from a persistent cache (warm); one same-process run of two passes;
and two runs with the requests submitted in seeded shuffled orders (warm).
The confirmatory hypothesis (H1a) compares a GB300 with an RTX PRO 6000
Blackwell Max-Q: cross-device graded flip rate minus the mean of the two
warm-warm floors, with a cluster bootstrap over items ($2{,}000$
resamples, benchmark-equal weights). Everything other than H1a and
the byte-identity hypothesis H1b (Section~\ref{sec:b-bi}) is
descriptive. Two more devices are descriptive: DGX Spark GB10 boards
(default-mode runs on one board, batch-invariant runs on a second, so
that every within-mode pair shares a board) and a desktop RTX 5080
(16\,GB, WSL2, a native build of the same pinned vLLM commit), each with
the same sixteen runs.

\paragraph{Metric.} A graded flip is an item whose correct/incorrect
verdict differs between two runs; rates are benchmark-equal means over
item-aligned run pairs. We also report byte identity of texts.

\subsection{Floors depend on what you hold fixed}

\begin{table}[t]
\centering
\caption{Study~B: graded flip rate (\%) between paired runs of
Qwen3-4B-Instruct-2507 on the same device, by what changed between them
(benchmark-equal mean over pairs; number of pairs in parentheses). Warm
= persistent compile cache; cold = empty cache. GB300 vs.\ RTX PRO 6000
is the preregistered confirmatory pair; the GB10 and RTX 5080 columns
are descriptive.}
\label{tab:floors}
\begin{tabular}{lrrrr}
\toprule
Changed between the two runs & GB300 & RTX PRO & GB10 & RTX 5080 \\
\midrule
\multicolumn{5}{l}{\emph{Default kernels}} \\
Nothing (same process, two passes) & 0.00 (1) & 0.00 (1) & 4.74 (1) & 0.00 (1) \\
Fresh process, warm cache & 0.01 (3) & 0.00 (3) & 0.00 (3) & 2.73 (3) \\
Fresh process, both cold & 3.19 (1) & 0.00 (1) & 4.74 (1) & 4.63 (1) \\
Cold vs.\ warm cache & 1.60 (6) & 3.68 (6) & 2.37 (6) & 3.59 (6) \\
Request order shuffled (warm) & 3.66 (6) & 3.92 (6) & 4.55 (6) & 4.29 (6) \\
\midrule
\multicolumn{5}{l}{\emph{Batch-invariant}} \\
Nothing (same process, two passes) & 0.00 (1) & 0.00 (1) & 0.00 (1) & 0.00 (1) \\
Fresh process, warm cache & 0.00 (3) & 0.00 (3) & 0.00 (3) & 0.00 (3) \\
Fresh process, both cold & 0.00 (1) & 0.00 (1) & 0.00 (1) & 0.00 (1) \\
Cold vs.\ warm cache & 3.46 (6) & 0.00 (6) & 0.00 (6) & 0.00 (6) \\
Request order shuffled (warm) & 0.00 (6) & 0.00 (6) & 0.00 (6) & 0.00 (6) \\
\bottomrule
\end{tabular}
\end{table}

Table~\ref{tab:floors} is the main result. Under default kernels, a warm
restart in the same order is essentially exact on the GB300, the RTX
PRO 6000 and the GB10 ($0.013\%$, $0\%$ and $0\%$; Clopper--Pearson
95\% upper bounds $0.09\%$, $0.04\%$ and $0.04\%$, pooling each device's
three pairs as independent trials; per single pair the zero-flip bound is
$0.13\%$). The RTX 5080 is the
exception: its warm restarts flipped $2.73\%$ of graded answers (they
were exact under Rane's smaller output caps; Section~\ref{sec:b-bi}). Changing the order in which the same requests are submitted
flips $3.7$--$4.6\%$ on every device. Starting from an empty compile
cache is not one effect but a draw: on the GB300 one cold start produced
texts identical to the warm runs on all but $0$--$2$ items while the
other differed on $3.2\%$ of graded answers, so its six cold-vs.-warm
pairs average $1.6\%$; on the RTX PRO 6000 both cold starts matched each
other and both differed from the warm runs ($3.7\%$); on the GB10 and the
RTX 5080 the two cold starts disagreed ($4.7$ and $4.6\%$). This is what
kernel configurations chosen by timing at startup would
produce~\cite{vllm58899}. Byte identity tells the same story at larger
magnitude: $70$--$75\%$ of texts differ under each of these changes
(GB300: $1{,}575$--$1{,}590/2{,}244$).

On every device the default-mode runs in the same request order fell
into a small number of output states, with runs in the same state
byte-identical: two on the RTX PRO 6000 and the GB10, three on the RTX
5080, and two on the GB300 (one of them split by $2$ texts). Which state a run
landed in was not fixed by the cache. On the RTX 5080 one of the three
warm restarts matched a cold start rather than the other two warm
restarts, and the third state was the other cold start. On the GB10 the
two passes of the same-process run landed in different states, so its
same-process floor is $4.74\%$, not $0$; on the other three devices the
second pass matched the first. On every device the state lined up with
the scheduler's preemption count: GB10 $2{,}037$ vs.\ $2{,}052$ (the
two-pass run $4{,}089$, one pass of each); GB300 $1{,}524$ for the warm
runs and the matching cold start vs.\ $1{,}663$ for the other; RTX PRO
6000 $1{,}786$ warm vs.\ $1{,}861$ for both cold starts; RTX 5080
$1{,}837$, $1{,}924$ and $2{,}202$. Because preemption depends on output
lengths, the count marks the state rather than showing that it causes
it. We did not isolate what sets the state at startup; FlashInfer's
startup autotuning is enabled on all four devices, so it does not by
itself explain why only the RTX 5080's warm restarts differed.

\subsection{The floor does not transfer across devices}

Between the GB300 and the RTX PRO 6000 (warm restarts, same order), $3.89\%$
of graded answers flip; the excess over the mean warm-warm floor is
$+3.89$ points (95\% CI $2.90$--$4.97$). H1a, the preregistered
confirmatory hypothesis, is supported. Accuracy on the two devices
differs by $0.3$ points (benchmark-equal; $71.0$ vs.\ $71.3$), so the
score gap is small while the item churn is not. Descriptively, the
other devices behave the same way (Table~\ref{tab:cross}). Accuracy of
the warm restarts ranged only from $70.5$ to $71.3$ across all four GPUs. The device effect is real,
but on this evidence it is not larger than reordering the requests on
one device: the Stations' reordering floors ($3.7$ and $3.9\%$; cluster-bootstrap
upper bounds $4.5$ and $4.7\%$) sit inside the device interval. The items it moves are partly the same fragile items: of $114$
items whose verdict differs between one GB300 and one RTX PRO 6000 warm run,
$46$ also flip under one GB300 reordering and $57$ under one RTX PRO 6000
reordering.

\begin{table}[t]
\centering
\caption{Study~B: cross-device graded flip rate (\%) between warm
restarts in the same order (default kernels, $3\times3$ run pairs), the
excess over the mean of the two devices' warm-warm floors, and its 95\%
cluster-bootstrap interval. First row: preregistered H1a; others
descriptive.}
\label{tab:cross}
\begin{tabular}{lrrr}
\toprule
Device pair & Cross & Excess & 95\% CI \\
\midrule
GB300 vs.\ RTX PRO 6000 & 3.89 & 3.89 & 2.90--4.97 \\
GB10 vs.\ GB300 & 4.24 & 4.23 & 3.15--5.54 \\
GB10 vs.\ RTX PRO 6000 & 4.43 & 4.43 & 3.21--5.72 \\
RTX 5080 vs.\ GB300 & 4.00 & 2.63 & 1.79--3.59 \\
RTX 5080 vs.\ RTX PRO 6000 & 3.84 & 2.48 & 1.83--3.19 \\
RTX 5080 vs.\ GB10 & 4.97 & 3.61 & 2.67--4.71 \\
\bottomrule
\end{tabular}
\end{table}

For a reader, the practical consequence is that a floor measured by
restarting a warm server and resubmitting the same job is usually close
to zero, can be several points on a consumer GPU, and says almost nothing
about the noise the result will meet when someone else runs it: in a
different order, from a fresh install, or on another GPU.

\subsection{Batch invariance holds within one kernel-table family}
\label{sec:b-bi}

The preregistered hypothesis H1b was that batch-invariant outputs are
byte-identical across all six device pairs and across cold and warm
restarts within each device, with one mismatching item failing a pair.
H1b failed. The preregistration predicted passes within each device and
among the three sm12x devices and called the GB300 against them
genuinely uncertain; the sm12x predictions held and the GB300 pairs
failed. Under the protocol, pairs with the RTX 5080 (a native build) are
device-plus-build pairs reported beside, not inside, the overall verdict,
which rests on the GB300, RTX PRO 6000 and GB10. With \texttt{VLLM\_BATCH\_INVARIANT=1}, the RTX PRO 6000, the
GB10 and the RTX 5080 were each byte-identical across every pair of their
runs (cold, warm, same-process and shuffled), and the three devices were
byte-identical to each other on all $2{,}244$ texts. The GB300 was not:
its shuffled orders and warm restarts were byte-identical and its two
cold starts matched each other, but every cold-vs.-warm pair differed, on
$1{,}643/2{,}244$ texts ($3.46\%$ graded flips), and its texts differed
from the other three devices on $1{,}697$--$1{,}709$ items. So H1b's pairs
pass among and within the three sm12x devices, and fail for every pair
involving the GB300 and for the GB300's own cold-vs.-warm pairs.

The likely reason is visible in vLLM at the pinned build: under batch
invariance it uses breakable CUDA graphs with tuned matmul tiles only
when its table for the GPU family covers the model's shapes. The three
sm12x devices (RTX PRO 6000, GB10 and the consumer RTX 5080) share one
table that covers Qwen3-4B; the GB300's Blackwell (sm10x) table does not,
so the GB300 runs batch-invariant matmuls on default tiles through the
compiled path, where startup autotuning can differ~\cite{vllm58899} and
device- and even repeat-dependent kernel configurations are
known~\cite{cooper2026,luni2026}. We take this as a GB300 instance of the
mechanism in vLLM \#58899, not as a new mechanism. Batch invariance can
therefore make different GPUs agree, a desktop card included, but only
where the engine runs the same kernels on them; whether it does is a
property of the build and the model's shapes, not of the flag.

\paragraph{Matched to Rane.} With Rane's per-benchmark caps (GSM8K
$768$, MATH-500 $4{,}096$, others $1{,}024$) and otherwise our fixed
scheduler settings, three warm restarts flipped $0$ graded answers on
each of the GB300, the RTX PRO 6000 and a consumer RTX 5080 (all three
texts byte-identical in every pair on each GPU; Clopper--Pearson 95\%
upper bound $0.04\%$ per device), against Rane's $1.38\%$ restart floor
on an RTX 5070 Ti. The RTX 5080 uses the same GB203 chip as the 5070 Ti.
Under our main caps, however, the same RTX 5080 flipped $2.73\%$ between
warm restarts (Table~\ref{tab:floors}), the same order as Rane's figure,
while the other three GPUs stayed at or near $0$. The main caps produce
far more preemption on this 16\,GB card ($1{,}837$--$2{,}202$ per run vs.\
$251$ under Rane's caps). So a nonzero restart floor on consumer Blackwell
hardware is real, and whether it appears depends on the load, not only on
the GPU. Our restarts reuse a compile cache, and Rane's configuration
differs in scheduler limits (e.g.\ $128$ sequences); the comparison does
not say Rane's floor is wrong. Across GPUs the same matched runs differed
as in the main arm: the RTX 5080 flipped $4.4\%$ of graded answers against
the GB300 and $4.9\%$ against the RTX PRO 6000 (one run pair each).

\subsection{Serving-path screen on Study A's configuration}
\label{sec:screen}

The screen (descriptive in the protocol) re-runs Study~A's path: Qwen3-1.7B
on the GB300 through vLLM's HTTP server, client concurrency $96$, budget
$4{,}096$, batch-invariant mode off. It approximates rather than repeats
Study~A: the vLLM build is Study~B's, the attention backend is forced to
FlashAttention, the items are the $2{,}244$ Study~B items, and each arm
uses three fresh server containers (warm compile cache) with one factor
changed. The reference arm turns prefix caching off explicitly. The
offline arm is Study~B's offline engine with its fixed scheduler caps, so
it changes path and scheduler limits together. A reference-identical arm
(budget $4{,}096$) gives three more reference replicates.

\begin{table}[t]
\centering
\caption{Serving-path screen (descriptive; Qwen3-1.7B, GB300, three fresh
servers per arm). Floor: graded flip rate between the arm's own restarts
(range over its pairs). Vs.\ ref.: mean flip rate between the arm's runs
and the reference runs. Excess: that rate minus the mean of the two
floors, with 95\% cluster-bootstrap interval. Accuracy: benchmark-equal
mean.}
\label{tab:screen}
\small
\begin{tabular}{lrrrr}
\toprule
Arm & Floor (\%) & Vs.\ ref.\ (\%) & Excess (pts) & Acc. \\
\midrule
Reference (HTTP, conc.\ 96, no prefix cache) & 4.7--6.1 & -- & -- & 56.8 \\
Reference replicate & 5.4--6.0 & 5.4 & $-0.2$ [$-0.5$, $0.0$] & 56.4 \\
Prefix caching on & 4.8--5.3 & 5.7 & $+0.4$ [$0.1$, $0.7$] & 56.9 \\
Offline engine, fixed caps & 0.00 & 5.8 & see text & 55.9 \\
HTTP, concurrency 1 & 0.00 & 6.6 & see text & 56.6 \\
Budget 768 & 4.4--5.6 & 7.9 & $+2.5$ [$1.8$, $3.4$] & 53.4 \\
FP8 KV cache & 7.8--7.9 & 10.9 & $+4.2$ [$3.2$, $5.4$] & 55.6 \\
\bottomrule
\end{tabular}
\end{table}

Table~\ref{tab:screen} answers the question Study~A left open, as far as
a screen can. Through the HTTP server at concurrency $96$, three fresh
servers with prefix caching off disagree with each other on
$4.7$--$6.1\%$ of graded answers and about $62\%$ of texts
($1{,}380$--$1{,}434/2{,}244$), with no intervening pass and no cache
state carried between them. Prefix caching added $0.4$ points to that
floor. The offline engine with fixed caps reproduced all $2{,}244$ texts
across its three fresh starts (equal preemption counts, $594$ each), and
its runs differ from the HTTP runs on $5.8\%$ of graded answers, about the
HTTP floor itself: the offline arm is a stable point inside the HTTP
arm's spread, and the excess formula, which subtracts a mean of $5.5$ and
$0$, would overstate a difference. Most of Study~A's same-process noise
is therefore a property of the HTTP serving path at production
concurrency, not of the process state between its passes. The
concurrency-1 arm locates it further: the same HTTP server, client and
settings with one request in flight reproduced every text across fresh
servers (all three pairs, $0/2{,}244$ texts different), so the HTTP path itself is not the problem; which
requests share a forward pass, which depends on arrival timing at
concurrency $96$, is. Like the offline arm, it differs from the
reference on about the reference's own floor ($6.6\%$).
This also explains why Study~A's flip rates were four to six times
Rane's~\cite{rane2026}: Rane measured the offline engine. The two
remaining arms are not serving noise in the same sense: a $768$-token
budget truncated $252$--$260$ answers per run against $55$--$69$ at
$4{,}096$ and moved accuracy $3.3$ points, and FP8 KV raised the floor
itself to $7.8\%$ while keeping accuracy within $1.1$ points. Against a
floor of about $5.5\%$ the screen ranks no factor as the largest
contributor; the HTTP-versus-offline contrast is the one that matters.

\section{Discussion}

The sources of greedy noise we could separate are, in our setup: dynamic
batching through an HTTP server at production concurrency ($4.7$--$6.1\%$ of graded answers
between fresh servers, Section~\ref{sec:screen}), request order in the
offline engine ($3.7$--$4.6\%$), device ($3.8$--$5.0\%$), cold
compilation (up to $4.7\%$, depending on the start), and, on the consumer
RTX 5080, a warm restart itself ($2.7\%$); prefix caching added
little on top of the first. A warm restart of the offline engine in the same order measures
none of the others. Each has a cheap check. Before reading scores, count the outputs that
stopped with \texttt{finish\_reason=length}. Measure the floor from at
least three fresh servers and at least two request orders, starting from
the cache state readers will have, and report the paired flip rate with
an interval next to any accuracy change, as Rane
recommends~\cite{rane2026}. Score fixed outputs twice in different
orders. If comparisons will be run on more than one GPU, measure the
cross-device rate too, because it is not implied by any single-device
floor. Batch-invariant serving is the strongest remedy we tested, but it
has to be verified per device: on three GPUs sharing one kernel table
it held across everything we varied and across the three devices, and on
the GB300 it held only within a cache state.
Pinning the compile path (one frozen compile cache, or compilation
disabled) is the obvious next step and remains to be tested.

\paragraph{Limitations.} One engine (vLLM at two commits; Study~B in a
container and, on the RTX 5080, a native build of one commit), one GPU family
(Blackwell), two models of one family, greedy decoding, development
splits. Study~A was exploratory; its rerun is one pair with an
intervening pass. In Study~B, cold-start floors rest on one cold-cold pair
per device and mode, and the GB10 and RTX 5080 results are descriptive. Intervals are
item-sampling error conditional on the runs, not run-to-run variance of
the floors themselves. We do not identify which kernels differ between
devices. Nothing here estimates how often published comparisons are
reversed by these sources.

\section{Conclusion}

Greedy evaluation under batched serving is repeatable only with respect
to what is held fixed. In vLLM's offline engine with fixed scheduler
caps, holding the process, cache, order and device fixed gives a floor
near zero on three of four GPUs (not on a consumer card under load), and
changing any one of the last three flips up to a few percent of graded
answers. Through an HTTP server at production
concurrency the floor between fresh servers is already a few percent. A rerun floor is
therefore a property of a configuration, not of a model. Measure it the
way readers will rerun it, report it next to any small gap, and verify
batch invariance per device before relying on it.

\paragraph{Reproducibility.} Study~A score records, run metadata, serve
and run scripts and the dated lab notebook are public in the mom-lab
repository (\url{https://github.com/RonanLabsAI/mom-lab}, directories
\texttt{results/step1/} and \texttt{results/protocol/}); stored generation files are available from
the author on request. Study~B's protocol, amendments, runner scripts and
frozen hashes are public in the preregistration
repository~\cite{r1prereg}; its outcome record will be added there.
The IFEval reproduction is in the upstream issue~\cite{lmeval}.

\paragraph{AI-assistance disclosure.} Experiments were designed,
executed, and drafted with AI-agent assistance under the supervision of
the author, who verified every number reported here and is responsible
for every claim.

\sloppy


\begin{thebibliography}{99}
\bibitem{rane2026} Rane, S. Exact on Paper: Which LLM Serving Shortcuts Flip Graded Answers, Measured Against the Noise of Reordering the Same Requests. arXiv:2611.29663, 2026.
\bibitem{blagojevich2026} Blagojevich, A., and Sunderland, T. The Noise Floor of a Quantization Comparison: Engine, Restart, Batch and Kernel Drift, Measured against 8-bit and 4-bit Effects in Two Decision Models. arXiv:2611.15671, 2026.
\bibitem{pape2026} Pape, D., Evertz, J., and Sch\"onherr, L. The Silent Hyperparameter: Quantifying the Impact of Inference Backends on LLM Reproducibility. arXiv:2605.19537, 2026.
\bibitem{patodiya2026} Patodiya, A. Same Request, Different Answer: Quantization Amplifies Cache-Induced Divergence in LLM Serving. arXiv:2609.04748, 2026.
\bibitem{zhangspec2025} Zhang, R.~H., Dey, S., Mishra, A., Wu, H., Li, B., and Zhang, R. Correctness Forensics for Batch Speculative Decoding: Diagnosing the Ragged Tensor Problem. Findings of EMNLP 2026. arXiv:2510.22876, 2025.
\bibitem{vitale2026} Vitale, G. DriftBench: Measuring and Predicting Infrastructure Drift in LLM Serving Systems. Proceedings of Machine Learning and Systems (MLSys), 2026.
\bibitem{vllm58899} vLLM Project. Greedy output changes between restarts, also with VLLM\_BATCH\_INVARIANT=1. GitHub issue \#58899, opened 2026-09-27, accessed 2026-11-29. \url{https://github.com/vllm-project/vllm/issues/58899}
\bibitem{r1prereg} RonanLabs. R1: cross-device noise floors (preregistration, protocol v1 and amendments). \url{https://github.com/RonanLabsAI/preregistrations}, studies/r1-cross-device-floors, 2026.
\bibitem{li2026flide} Li, B., Song, J., Fei, H., Hsu, W., and Lee, M.~L. Flide: Accelerating Decision Inference with Exact State Forking. arXiv:2610.42148, 2026.
\bibitem{luni2026} Lu, D., and Ni, Z. How Far Does Second-Order Linear Response Predict Quantization Mismatch? Pre-Registered Measurements on Five Language Models. arXiv:2611.12634, 2026.
\bibitem{qwen3} Qwen Team. Qwen3 Technical Report. arXiv:2505.09388, 2025.
\bibitem{ifeval} Zhou, J., et al. Instruction-Following Evaluation for
Large Language Models. arXiv:2311.07911, 2023.
\bibitem{lmeval} EleutherAI. lm-evaluation-harness.
\url{https://github.com/EleutherAI/lm-evaluation-harness} (issues \#4213, \#4602).
\bibitem{vllm} Kwon, W., et al. Efficient Memory Management for Large
Language Model Serving with PagedAttention. SOSP 2023. arXiv:2309.06180.
\bibitem{atil2024} Atil, B., et al. Non-Determinism of ``Deterministic'' LLM Settings. arXiv:2408.04667, 2024.
\bibitem{song2024} Song, Y., et al. The Good, The Bad, and The Greedy: Evaluation of LLMs Should Not Ignore Non-Determinism. arXiv:2407.10457, 2024.
\bibitem{yuan2025} Yuan, J., et al. Understanding and Mitigating Numerical Sources of Nondeterminism in LLM Inference. arXiv:2506.09501, 2025.
\bibitem{he2025} He, H., and Thinking Machines Lab. Defeating Nondeterminism in LLM Inference. Thinking Machines Lab: Connectionism, 2025. \url{https://thinkingmachines.ai/blog/defeating-nondeterminism-in-llm-inference/}
\bibitem{vllmbi} vLLM Project. Batch Invariance. vLLM documentation, accessed 2026-11-25. \url{https://docs.vllm.ai/en/latest/features/batch_invariance/}
\bibitem{sglang2025} SGLang Team. Towards Deterministic Inference in SGLang and Reproducible RL Training. LMSYS blog, 2025. \url{https://lmsys.org/blog/2025-09-22-sglang-deterministic/}
\bibitem{kadadekar2026} Kadadekar, S. A Paired Testing Protocol for Batch-Conditioned Refusal Robustness in LLM Serving. arXiv:2605.27763, 2026.
\bibitem{chu2026} Chu, K., et al. MarginGate: Sparse Margin-Triggered Verification for Batch-Invariant LLM Inference. arXiv:2605.30218, 2026.
\bibitem{qin2026} Qin, J., et al. Vosti: Specifying, Implementing, and Verifying Deterministic LLM Inference. arXiv:2609.38981, 2026.
\bibitem{cooper2026} Cooper, L., et al. Accelerating the Mitigation of LLM Inference Nondeterminism Across GPU Architectures. arXiv:2609.25624, 2026.
\bibitem{madaan2024} Madaan, L., et al. Quantifying Variance in Evaluation Benchmarks. arXiv:2406.10229, 2024.
\bibitem{miller2024} Miller, E. Adding Error Bars to Evals: A Statistical Approach to Language Model Evaluations. arXiv:2411.00640, 2024.
\bibitem{hochlehnert2025} Hochlehnert, A., et al. A Sober Look at Progress in Language Model Reasoning: Pitfalls and Paths to Reproducibility. arXiv:2504.07086, 2025.
\bibitem{desouza2026} de Souza, R.~G., and Panisson, A.~R. Who Thinks Best Depends on How Long You Let Them: Budget-Dependent Rankings in LLM Evaluation. arXiv:2608.12150, 2026.
\bibitem{verma2026} Verma, L. Inference for Reasoning Models: Practical Lessons from Evaluation and Serving. arXiv:2611.10845, 2026.
\bibitem{biderman2024} Biderman, S., et al. Lessons from the Trenches on Reproducible Evaluation of Language Models. arXiv:2405.14782, 2024.
\end{thebibliography}
\end{document}